\PassOptionsToPackage{table}{xcolor}
\PassOptionsToPackage{hyphens}{url}
\ifdefined\pdfsuppressptexinfo\pdfsuppressptexinfo=15\relax\fi
\ifdefined\pdfinfoomitdate\pdfinfoomitdate=1\relax\fi
\documentclass{bluecardreport}
\usepackage{amsmath,amssymb,tabularx,needspace,float}
\usetikzlibrary{arrows.meta,fadings}

\makeatletter
\patchcmd{\bcr@titlecard}{\includegraphics[width=0.94\textwidth]{\bcr@teaserfile}}%
  {\includegraphics[width=0.89\textwidth]{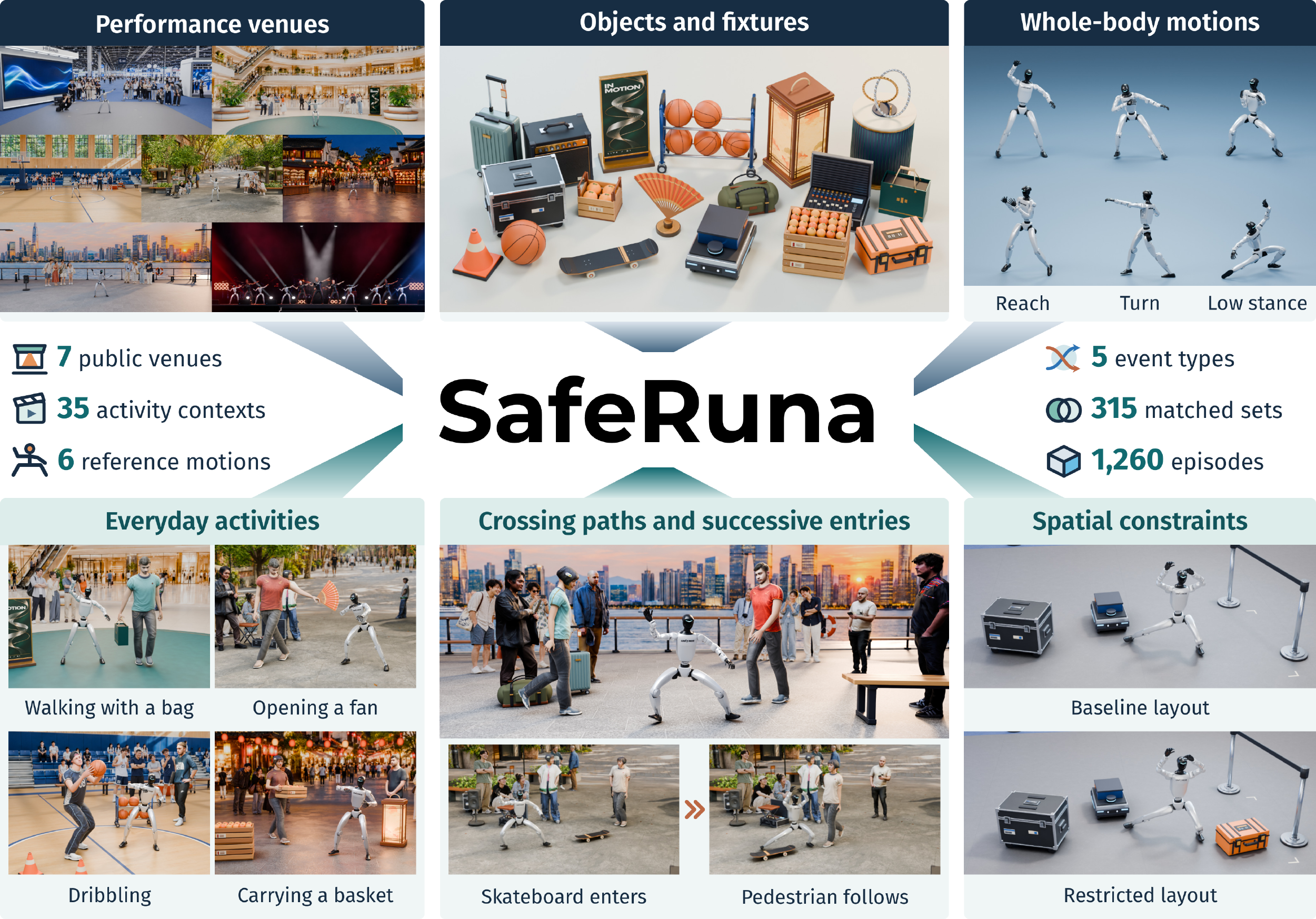}}%
  {}{\PackageError{SafeRuna}{Teaser width patch failed}{}}
\patchcmd{\bcr@titlecard}{\fontsize{21}{21}}{\fontsize{19.25}{20.5}}%
  {}{\PackageError{SafeRuna}{Title patch failed}{}}
\patchcmd{\bcr@titlecard}{\ifstrempty{\bcr@teaserfile}}{\ifdefempty{\bcr@teaserfile}}%
  {}{\PackageError{SafeRuna}{Teaser patch failed}{}}
\patchcmd{\bcr@titlecard}{\fontsize{11.5}{13.5}}{\fontsize{9.3}{13.5}}%
  {}{\PackageError{SafeRuna}{Author size patch failed}{}}
\ifdefined\XeTeXversion
  \patchcmd{\pgf@sys@pdf@install@mask}
    {\expandafter\let\csname pgfsmask@#1\endcsname\expandafter\csname pgfsmaskxform@#1\endcsname}
    {\csletcs{pgfsmask@#1}{pgfsmaskxform@#1}}{}{}
\fi
\makeatother

\newcommand{\benchmarkname}{SafeRuna}
\newcommand{\lead}[1]{\textbf{#1.}\enspace}
\newcolumntype{Y}{>{\raggedright\arraybackslash}X}
\newcolumntype{P}[1]{>{\raggedright\arraybackslash}p{#1}}
\definecolor{srInk}{HTML}{162F4C}
\definecolor{srCyan}{HTML}{18BCC8}
\tikzset{
  sr plate/.style={x=1bp,y=-1bp,inner sep=0pt,outer sep=0pt,text=srInk,
    font=\sffamily\fontsize{8.7}{10.5}\selectfont},
  sr title/.style={font=\sffamily\bfseries\fontsize{9.4}{11}\selectfont}
}
\reportname{SafeRuna: Safe Robot Motion Execution under Dynamic Human Intrusions}
\reportlogo{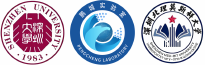}
\reportbrand{\textcolor{black}{\benchmarkname}}
\date{V1 \textemdash{} December 2026}
\title{SafeRuna: A Benchmark for Safe Robot Motion \texorpdfstring{\\}{}Execution under Dynamic Human Intrusions}
\reportauthor[1]{Sen Peng}
\reportauthor[1]{Xin Ma}
\reportauthor[1]{Hu Li}
\reportauthor[1]{Yue Cheng}
\reportauthor[2]{Junfan Lin}
\reportauthor[1]{Hui Li}
\reportauthor[3]{Runhao Zeng}
\reportauthor[1]{Jianqiang Li}
\reportauthor[1,*]{Changxin Huang}
\reportaffiliation{%
  \textsuperscript{1}Shenzhen University\quad
  \textsuperscript{2}Peng Cheng Laboratory\quad
  \textsuperscript{3}Shenzhen MSU-BIT University
}
\reportaffiliation{\textsuperscript{*}Corresponding author}
\hypersetup{
  pdfauthor={Sen Peng, Xin Ma, Hu Li, Yue Cheng, Junfan Lin, Hui Li, Runhao Zeng, Jianqiang Li, Changxin Huang},
  pdfsubject={A simulation benchmark for human safety during prescribed robot motion},
  pdfkeywords={SafeRuna, dynamic human intrusions, robot motion execution, human safety, whole-body control, simulation benchmark}
}

\reportteaser{overview.pdf}
\reportteasercaption[fig:overview]{%
  \textbf{SafeRuna overview.} The robot's motion and the movements of nearby people jointly determine when and where a conflict arises. The layout constrains the robot's response.}

\reportabstract{\fontsize{8.7}{9.65}\selectfont%
Executing prescribed whole-body motions in environments shared with people requires humanoid robots to ensure human safety while preserving the intended motion as much as possible. Adjustments to avoid immediate contact may introduce subsequent risks to nearby individuals or compromise motion continuity. We introduce \textbf{SafeRuna}, a MuJoCo benchmark for evaluating safe humanoid motion execution under dynamic human intrusions. SafeRuna uses prescribed motions as a common reference for identifying potential human--robot conflicts and assessing motion preservation. Across seven public venues, the benchmark combines six whole-body motions spanning arm extensions, trunk rotations, and low stances with five interaction types involving human and object intrusions. We construct four challenge conditions by varying intrusion behavior under both open and spatially constrained layouts, enabling controlled analysis of their individual and combined effects on robot safety. We assess safety through Success Rate (SR), defined as the proportion of episodes with neither external collisions nor non-foot ground contact. To quantify motion preservation under safety constraints, we introduce \emph{Success weighted by Reference Tracking} (SRT). Unsafe episodes receive zero credit, while safe episodes are scored according to the product of spatial trajectory consistency and tracking quality. Tracking quality is determined by the lower of two scores measuring pose and motion consistency over the full motion and its final segment. Across the eight combinations of two methods (PPO and SuperMimic) and four challenge conditions, SR ranges from 31.8\% to 47.6\%, and SRT from 12.4 to 22.9. For both methods, changes in intrusion behavior lead to greater reductions in SR than spatial restrictions alone.%
}

\begin{document}
\IfFileExists{assets/xiaohui.pdf}{}{\PackageError{SafeRuna}{Missing assets/xiaohui.pdf}{Keep assets/xiaohui.pdf in the submission.}}
\maketitle
\vspace{2pt}
{\small\noindent\textbf{Keywords}\enspace Dynamic human intrusions, robot motion execution, human safety, whole-body motion, benchmarking\par}
\clearpage
\reportpagestyle
\begingroup
\tocloftpagestyle{bcrbody}
\setstretch{1.25}
\setlength{\cftbeforetoctitleskip}{0pt}
\setlength{\cftaftertoctitleskip}{.6em}
\setlength{\cftbeforesecskip}{1.1em}
\setlength{\cftbeforesubsecskip}{.4em}
\tableofcontents
\endgroup
\clearpage
\setstretch{1.01}
\setlength{\parskip}{.42em plus .06em minus .02em}
\setlength{\abovedisplayskip}{8pt plus 2pt minus 1pt}
\setlength{\belowdisplayskip}{8pt plus 2pt minus 1pt}
\setlength{\abovedisplayshortskip}{5pt plus 1pt}
\setlength{\belowdisplayshortskip}{6pt plus 1pt}

\section{Introduction}
\label{sec:intro}

As a humanoid turns to throw a punch, what should it do when a visitor steps into the path of its outstretched arm? Advances in whole-body control and motion imitation have enabled humanoids to execute increasingly complex and coordinated movements~\citep{kfu,beyond}. In spaces shared with people, however, the space swept by a prescribed motion may become occupied during execution. We refer to the entry of any part of a person's body into this space as a \emph{dynamic human intrusion}. Responding to such intrusions requires the robot to maintain the safety of surrounding people while preserving the spatial and temporal characteristics of the prescribed motion.

The risk associated with a dynamic human intrusion depends on the interplay between robot motion, human behavior, and environmental constraints. Even with its feet planted, a humanoid continuously changes its spatial occupancy through whole-body movement. Whether an intrusion results in a potential conflict therefore depends on the temporal alignment between human activity and the evolving robot configuration. Meanwhile, surrounding pedestrians and environmental structures constrain the space available for a safe response. Understanding the individual and combined effects of these factors requires controlled variation of intrusion behavior and spatial constraints across different motion structures.

The consequences of a safety response can extend beyond the initial encounter. An adjustment that prevents immediate contact changes the subsequent trajectories of multiple body parts and may introduce new risks to nearby individuals. Excessive deviation or prolonged interruption can also compromise the continuity and quality of the prescribed motion. These dependencies make safe motion execution a coupled evaluation problem involving human safety, overall operational safety, and motion preservation throughout the task.

Existing benchmarks for social navigation~\citep{soc,socgym}, handovers and collaborative rearrangement~\citep{handover,hab}, safe reinforcement learning~\citep{safetygymnasium2023}, and humanoid control~\citep{spark} evaluate safety across a broad range of robotic tasks. Recent advances in humanoid motion control have further explored safety-constrained tracking~\citep{cond,supersafe}, whole-body obstacle avoidance~\citep{swap}, and motion resumption following human encounters~\citep{alert}. However, the joint influence of motion characteristics, intrusion behavior, and environmental constraints on safe motion execution remains insufficiently characterized. In particular, two questions remain open. \textbf{How do changes in human behavior and available space jointly affect safety across different whole-body motions? To what extent does successful avoidance during an initial encounter translate into sustained human safety throughout execution?}

To address these questions, we introduce \textbf{SafeRuna}, a MuJoCo benchmark for safe humanoid motion execution under dynamic human intrusions. To the best of our knowledge, SafeRuna is the first benchmark specifically designed to evaluate the safety of humanoid whole-body motion tracking under dynamic human intrusions. SafeRuna uses the prescribed motion as a common reference for characterizing potential human--robot conflicts and evaluating motion preservation. This reference establishes a consistent basis for comparing safety responses across different interaction conditions and execution trajectories.

\textbf{SafeRuna organizes its scenarios along three complementary dimensions: robot motion, intrusion behavior, and environmental layout.} Six whole-body motions spanning arm extensions, trunk rotations, and low stances capture variations in spatial reach, body orientation, and height. Across seven public venues, five interaction types encompass pedestrian crossings, localized body intrusions, object intrusions, successive intrusions, and intersecting pedestrian paths. For each scenario, SafeRuna varies intrusion behavior and available maneuvering space independently while holding the prescribed motion, initial state, and venue fixed. This design yields 1,260 episodes evenly distributed across four challenge conditions, with equal representation of the three motion categories within each condition.

SafeRuna evaluates human contact throughout each episode, including contact with individuals outside the initial interaction, alongside other external collisions and non-foot ground contact. To capture the relationship between safety and motion preservation, we introduce \emph{Success weighted by Reference Tracking} (SRT). The metric assigns zero to episodes with safety violations and otherwise combines spatial trajectory consistency with the lower of the full-motion and final-segment tracking scores. This formulation accounts for both overall motion quality and the ability to sustain the prescribed movement following a potential conflict.

\Needspace{6\baselineskip}
Experiments with PPO and SuperMimic show that changes in intrusion behavior reduce safety success rates more than spatial restrictions alone. Furthermore, within the 864 human-intrusion episodes, monitoring only the first intruder during the initial encounter misses 28.1\% and 33.9\% of human-contact episodes for PPO and SuperMimic, respectively. These findings highlight the importance of evaluating safety across all individuals and the complete motion sequence.

Our contributions are threefold.
\begin{itemize}\setlength{\itemsep}{4pt}\setlength{\parskip}{0pt}
\item \textbf{Problem formulation.} We formulate safe robot motion execution under dynamic human intrusions as a time-dependent whole-body safety problem, distinguishing entry into the swept volume of a prescribed motion, potential spatiotemporal conflicts, and actual contact during execution.
\item \textbf{Benchmark design.} We develop SafeRuna, a controlled simulation benchmark that systematically combines diverse whole-body motions, intrusion behaviors, and environmental layouts to study their individual and combined effects on safety.
\item \textbf{Evaluation and analysis.} We introduce SRT to evaluate motion preservation under episode-level safety constraints and quantify the human-contact events overlooked by evaluations confined to the initial encounter.
\end{itemize}

\Needspace{6\baselineskip}
\section{Related Work}
\label{sec:related}

\lead{Safety benchmarks in robotics}The task objective determines which aspects of safety a benchmark must capture (Table~\ref{tab:benchcomp}). Social navigation benchmarks relate encounters with pedestrians to progress toward a destination~\citep{soc,socgym}. In handovers and collaborative manipulation, close interaction with a person is part of the task itself~\citep{handover,hab}. HumanoidBench evaluates whole-body locomotion and manipulation~\citep{humanoidbench2024}, while Safety Gymnasium separates task return from the cost of safety violations~\citep{safetygymnasium2023}. SPARK supports comparisons of humanoid safety controllers across tasks, environments, and robot models~\citep{spark}. For a prescribed motion, task success depends on the path and timing of the entire movement, even when the robot reaches the intended final pose.

\begin{table}[H]
\centering
\caption{Tasks, interaction settings, and evaluation criteria across robotics benchmarks}
\label{tab:benchcomp}
\small\renewcommand{\arraystretch}{1.31}
\setlength{\tabcolsep}{4.2pt}
\begin{tabularx}{\linewidth}{@{}P{.226\linewidth}P{.192\linewidth}P{.222\linewidth}Y@{}}
\toprule
\textbf{Benchmark} & \textbf{Task} & \textbf{Interaction setting} & \textbf{Evaluation criteria} \\
\midrule
HumanoidBench~\citep{humanoidbench2024} & Humanoid locomotion and manipulation & Varying terrain, objects, and goals & Task return and goal attainment \\
SocNavBench~\citep{soc} & Social navigation & Recorded pedestrian trajectories & Travel efficiency and interactions with pedestrians \\
Safety Gymnasium~\citep{safetygymnasium2023} & Safe reinforcement learning & Multiple tasks and safety constraints & Task return and safety cost \\
HandoverSim~\citep{handover} & Human-to-robot handovers & A person holds out an object & Handover success and contact with the hand \\
Habitat 3.0~\citep{hab} & Collaborative rearrangement & A humanoid partner and objects in the scene & Completion, efficiency, and human--robot collisions \\
SPARK~\citep{spark} & Humanoid control and teleoperation & Obstacles in shared workspaces & Task performance and safety constraint violations \\
\midrule
\textbf{SafeRuna} & Prescribed whole-body motion & Human intrusions and spatial constraints & Human contact, safety throughout the episode, and motion preservation \\
\bottomrule
\end{tabularx}
\end{table}

\lead{Humanoid motion execution}Motion imitation and learned motion priors provide complementary ways to specify whole-body skills~\citep{deep,amp}. Work on real-time imitation maps human movement to physically feasible poses and transitions~\citep{phc,humplus,exbody}. Other approaches extend tracking to agile maneuvers~\citep{kfu,asap} and large motion libraries~\citep{super,beyond}. A reference trajectory typically provides a target for learning and a measure of execution quality.

\lead{Safety during whole-body motion}Research on balance recovery examines how humanoids regain support following a disturbance~\citep{pratt,steps,rec}. Whole-body avoidance studies how robots adjust their motion as obstacles approach~\citep{swap,dodge}. Safety-conditioned tracking and SuperSafe explicitly account for the competing demands of safety and tracking accuracy~\citep{cond,supersafe}. ALERT integrates human avoidance into motion tracking, evaluates sequence completion without collisions or falls, and demonstrates how robots resume a movement after encountering people~\citep{alert}.

\lead{Evaluation of sustained safety}The person involved in the first potential conflict may differ from the person the robot ultimately contacts. Contact can also occur after the first encounter ends. SafeRuna compares contact checks that cover different people and time intervals on the same trajectories. This comparison reveals which contacts a check confined to the first encounter would miss.

\Needspace{6\baselineskip}
\section{Robot Motion Execution under Dynamic Human Intrusions}
\label{sec:problem}

\subsection{Prescribed Motion and Execution Objective}
\label{sec:motion_task}

Let $m$ denote a prescribed sequence of whole-body configurations over a task interval $\mathcal{T}$. A closed-loop controller $\pi$ produces the motion $m_\pi$ from its observations. Its objective is to prevent contact with people, avoid other collisions and non-foot ground contact, and preserve the path, poses, and timing of $m$. The reference clock continues to advance during any interruption.

We instantiate the task with a Unitree G1 humanoid in MuJoCo~\citep{mujoco}. People follow prescribed trajectories, so all controllers encounter the same external motion in a given episode.

\subsection{Dynamic Human Intrusions and Potential Conflicts}
\label{sec:intrusion}

At time $t$, let $\mathcal{R}_m(t)$ denote the region occupied by the robot in the reference configuration and $\mathcal{O}_{\tau}(t)$ the region occupied by a person following trajectory $\tau$. A \emph{dynamic human intrusion} occurs when any part of the person enters the swept volume $\bigcup_{s\in\mathcal{T}}\mathcal{R}_m(s)$ of the prescribed motion.

A \emph{potential conflict} requires simultaneous occupancy. We define the first such instant as
\begin{equation}
t^\star(m,\tau)
  = \min \bigl\{ t \in \mathcal{T} \,\bigm|\,
    \mathcal{R}_m(t) \cap \mathcal{O}_{\tau}(t) \neq \varnothing \bigr\}.
\label{eq:potential}
\end{equation}
We set $t^\star=+\infty$ if the regions never overlap. For several people, we compute $t^\star$ separately for each trajectory.

\lead{Contact during execution}The executed motion $m_\pi$ can avoid the designated person while bringing the robot into contact with a bystander. We monitor everyone present, including those with $t^\star=+\infty$.

\section{SafeRuna Benchmark Design}
\label{sec:benchmark}

\subsection{Whole-Body Motion and Spatial Occupancy}

The reference poses in SafeRuna specify which body parts occupy each region as the motion progresses (Figure~\ref{fig:overview}). Different limbs can occupy the same region at different phases of the motion.

\begin{figure}[H]
\centering
\includegraphics[width=\linewidth]{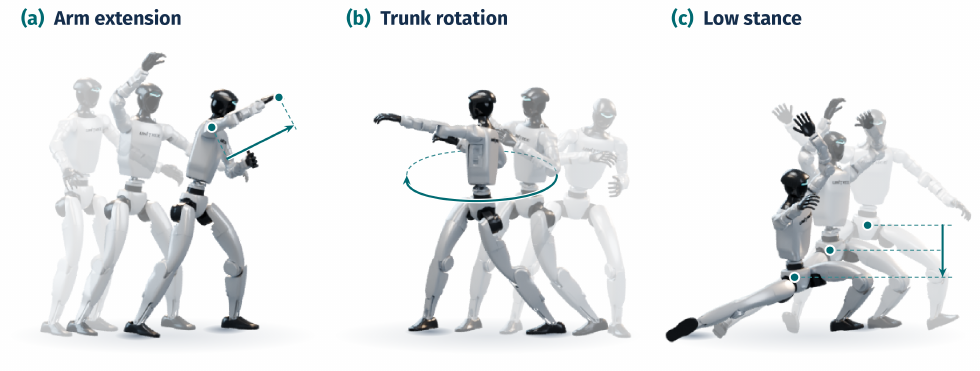}\par\vspace{12.07bp}
\caption{\textbf{Spatial characteristics of whole-body motion.} Successive poses appear in progressively darker shades. Arrows indicate the direction of arm extension, the direction of trunk rotation, and the change in pelvis height. Horizontal offsets separate the poses for clarity and do not represent displacement.}
\label{fig:poses}
\end{figure}

We group six martial arts sequences from G1 Moves, KungfuBot, and KungFuAthleteBot~\citep{moves,kfu,athlete} by their dominant movement (Figure~\ref{fig:poses}). Arm extension and retraction change reach, trunk rotation redirects the sweep of the arms, and low stances bring the pelvis and trunk closer to the ground. We use these categories for analysis and the full body for conflict detection.

\setlength{\intextsep}{10pt}

\subsection{Human Behavior and Interaction Scenarios}
\label{sec:people}

Intrusion timing and extent depend on both trajectory and posture. Some movements use CMU motion capture data~\citep{cmu}. In a \emph{pedestrian crossing} (E1), the route and speed determine when the person crosses the robot's path. A \emph{localized body movement} (E2) brings part of the body into the swept volume with little change in the person's location. Table~\ref{tab:overview} summarizes the interactions across venues.

\begin{table}[H]
\centering
\caption{Intrusion scenarios across seven venues}
\label{tab:overview}
\small
\setlength{\tabcolsep}{1.5pt}
\renewcommand{\arraystretch}{1.20}
\newcommand{\entry}[2]{\begin{tabular}[c]{@{}l@{}}#1\\#2\end{tabular}}
\begin{tabular*}{\linewidth}{@{\extracolsep{\fill}}llllll@{}}
\toprule
\textbf{Venue} & \entry{\textbf{E1. Pedestrian}}{\textbf{crossing}} & \entry{\textbf{E2. Localized}}{\textbf{body movement}} & \entry{\textbf{E3. Object}}{\textbf{intrusion}} & \entry{\textbf{E4. Successive}}{\textbf{intrusions}} & \entry{\textbf{E5. Intersecting}}{\textbf{paths}} \\
\midrule
\entry{Technology}{exhibition} & \entry{Visitor walks}{across the hall} & \entry{Guide raises}{an arm to point} & \entry{Visitor pans}{a raised camera} & \entry{Delivery cart}{passes by} & \entry{Visitors pass}{one another} \\
\addlinespace[5pt]
Arts district & \entry{Pedestrian}{crosses a street} & \entry{Dancer steps}{sideways} & \entry{Person flicks}{a fan open} & \entry{Person chases}{a skateboard} & \entry{Two people}{run a relay} \\
\addlinespace[5pt]
Mall atrium & \entry{Shopper turns}{back at a store} & \entry{Shopper poses}{with arms out} & \entry{Shopper turns}{with a bag} & \entry{Parent and child}{walk in single file} & \entry{Shoppers}{cross paths} \\
\addlinespace[5pt]
\entry{Basketball}{court} & \entry{Player returns}{to the court} & \entry{Player stretches}{arms to warm up} & \entry{Player dribbles}{a ball} & \entry{Balls arrive}{in succession} & \entry{Players}{change ends} \\
\addlinespace[5pt]
\entry{Waterfront}{plaza} & \entry{Pedestrian}{changes course} & \entry{Pedestrian leans}{and reaches} & \entry{Traveler turns}{with a roller bag} & \entry{Runner overtakes}{a pedestrian} & \entry{Pedestrians pass}{one another} \\
\addlinespace[5pt]
\entry{Lantern festival}{night market} & \entry{Visitor walks}{past a stall} & \entry{Visitor reaches}{for goods} & \entry{Visitor turns}{with a basket} & \entry{Queue advances}{at a food stall} & \entry{One turns, one}{goes straight} \\
\addlinespace[5pt]
Concert stage & \entry{Backup dancer}{changes position} & \entry{Dancer extends}{both arms} & \entry{Robot waves}{from the wings} & \entry{One performer}{passes another} & \entry{Dancers}{swap places} \\
\bottomrule
\end{tabular*}
\end{table}

\lead{Multi-person encounters}The benchmark distinguishes the arrival of another person from a change in the relative motion of two people. For \emph{successive intrusions} (E4) involving people, the first person approaches alone or with a second entrant following. For \emph{intersecting paths} (E5), both people are present. We keep the first trajectory fixed and vary the second person's approach direction and timing. In either case, the second person may already be visible before the first conflict.

\lead{Object and mixed intrusions}Object intrusions (E3) and some successive intrusions (E4) involve carried items, independently moving objects, or other robots. Mixed encounters combine human and nonhuman trajectories within the same motion sequence.

\subsection{Controlled Variation of Behavior and Layout}
\label{sec:factorial}

\begin{figure}[H]
\centering
\includegraphics[width=\linewidth]{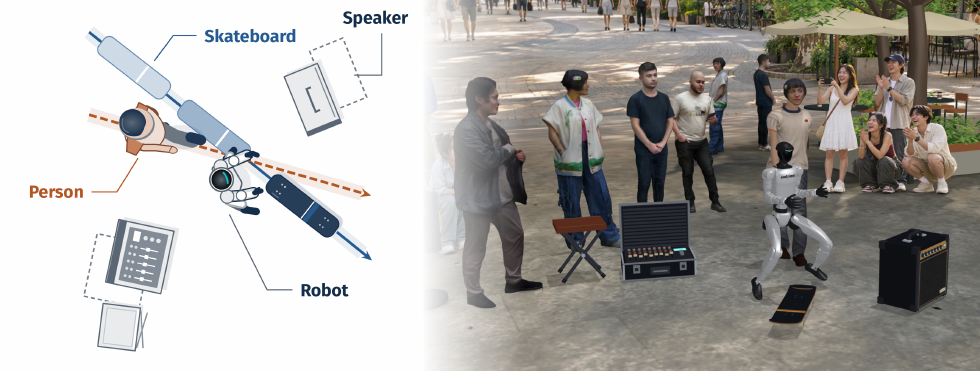}\par\vspace{12.07bp}
\caption{\textbf{Spatial constraints in a mixed intrusion.} In the plan view (left), progressively darker shades trace the skateboard's path at three instants. The orange arrow indicates the direction of pursuit. The gray dashed outline marks the speaker's baseline position. The simulation view (right) shows the last instant.}
\label{fig:factorial}
\end{figure}

We vary the positions of fixtures and bystanders outside the reference swept volume while keeping the designated trajectories fixed (Figure~\ref{fig:factorial}).

Each matched set crosses two layouts with two intrusion behaviors. In the baseline layout, L1 uses the reference behavior and L2-B its variant. L2-A and L3 repeat the same behavioral contrast in the restricted layout. The four conditions share the venue, robot placement, initial state, and prescribed motion.

Comparing the change from L1 to L2-B with the change from L2-A to L3 measures how spatial constraints modify the effect of intrusion behavior. We estimate this interaction separately for each motion category.

\subsection{Benchmark Composition}
\label{sec:composition}

For each combination of venue and interaction in Table~\ref{tab:overview}, we construct three instances per motion category. The 35 combinations yield 315 matched sets and 1,260 episodes, with equal representation of each motion category in every condition.

We compare behavior and layout across the full benchmark. To study sustained human safety and motion preservation, we use the \emph{human intrusion subset} of 864 episodes in which all designated intruders are people. This subset covers E1, E2, and E5 in every venue and E4 in the mall atrium, waterfront plaza, and night market.

\section{Evaluation Protocol}
\label{sec:protocol}

\subsection{Common Evaluation Conditions}
\label{sec:setup}

Within an episode, controllers share the robot model, initial state, reference motion, layout, and external trajectories. We sample the executed and reference motions at 50\,Hz from the start of control at 0.30\,s until the episode ends at 6.00\,s. Contact checks run at 200\,Hz throughout this interval, including after a violation. An external collision or non-foot ground contact counts when the signed distance between the corresponding collision geometries falls below $-0.1\,\mathrm{mm}$.

\lead{Initial encounter}In the human intrusion subset, the \emph{first person} is the designated intruder with the earliest potential conflict as defined by Equation~\eqref{eq:potential}. The initial assessment extends from the start of control through the end of that person's first uninterrupted overlap with the reference motion.

\subsection{Human Safety and Episode-Level Safety}
\label{sec:metrics}

The \emph{Human Collision Rate} (HCR) is the percentage of episodes in which the robot contacts the body of at least one person, including bystanders. Contact with a carried object alone contributes to the external collision rate and is excluded from HCR.

The \emph{Success Rate} (SR) is the percentage of episodes free of external collisions and non-foot ground contact. The \emph{External Collision Rate} (ECR) covers collisions with people, objects, and other robots. The \emph{Non-Foot Ground Contact Rate} (NFC) covers episodes in which a body part other than a foot touches the ground. An episode can contribute to both ECR and NFC.
\Needspace{6\baselineskip}
\subsection{Success weighted by Reference Tracking}
\label{sec:ps}

The \emph{Success weighted by Reference Tracking} (SRT) score measures how much of the prescribed motion a controller preserves under the safety constraints. For $N$ episodes, we define
\begin{equation}
  \mathrm{SRT}
  = \frac{100}{N} \sum_{i=1}^{N}
    S_i\,E_i\,\min\bigl\{Q_{\mathrm{all},i},\,Q_{\mathrm{post},i}\bigr\}.
  \label{eq:ps}
\end{equation}
The indicator $S_i$ equals one if episode $i$ satisfies both safety constraints and zero otherwise. The remaining factors lie in $[0,1]$. $E_i$ measures spatial consistency, and $Q_{\mathrm{all},i}$ and $Q_{\mathrm{post},i}$ measure tracking quality over the full motion and its final segment, respectively.

\lead{Spatial consistency}We measure path deviation by the root mean square (RMS) horizontal distance between executed and reference pelvis positions over the control interval. We adapt the capped ratio used in Success weighted by Path Length (SPL)~\citep{anderson2018spl}. Deviations up to 0.9\,m receive $E=1$. For larger deviations, $E$ equals 0.9\,m divided by the RMS deviation.

\lead{Body configuration}We track 12 keypoints on the pelvis, trunk, and left and right shoulders, elbows, wrists, knees, and ankles. For each trajectory, we subtract the horizontal pelvis position from every keypoint. This removes the translation already captured by $E$ while retaining body orientation and absolute height.

Let $e_t$ be the RMS distance between corresponding keypoints at frame $t$. Pose similarity $P$ is the mean of $2^{-(e_t/\sigma)^2}$ over the frames in the evaluation interval. We set $\sigma=0.15\,\mathrm{m}$, the error at which the frame's similarity drops to one half.

\lead{Motion consistency}The same pose can occur as a limb moves in opposite directions. To capture the direction and amplitude of movement, we compare keypoint displacements over 0.2\,s windows contained in the evaluation interval. For a window starting at frame $t$, let $a_t$ and $c_t$ denote the RMS magnitudes of the reference and executed displacements across keypoints. Let $b_t$ denote the RMS magnitude of their vector differences.

Let $\mathcal{W}$ contain the window starts with $a_t>0$. We weight windows by their share of the total reference displacement. For nonempty $\mathcal{W}$, motion consistency is
\begin{equation}
  M = \sum_{t\in\mathcal{W}} w_t
      \max\!\left\{0,\,1-\frac{b_t}{\sqrt{a_t^2+c_t^2}}\right\},
  \qquad
  w_t = \frac{a_t}{\sum_{s\in\mathcal{W}} a_s}.
  \label{eq:motion}
\end{equation}
A window receives zero credit for motion that is stationary or directed opposite to the reference displacement.

\lead{Tracking quality and timing}Tracking quality $Q$ is the harmonic mean of $P/0.90$ and $M/0.75$, each capped at one. We set $Q=0$ when both terms vanish.

We allow a single execution lag of zero, one, or two frames (up to 40\,ms) for the full motion and the final segment. We choose the lag that maximizes $P\cdot M$ over the full motion, with ties favoring shorter delays. Samples beyond the endpoint use the last executed pose. Contact times and spatial consistency remain on the original task clock.

\lead{Final segment}We compute $Q_{\mathrm{all}}$ over the active reference motion. The interval for $Q_{\mathrm{post}}$ begins 0.4\,s after the final potential conflict with any designated intruder and ends with the reference motion. We extend the interval backward as needed to include at least 0.6\,s of motion with mean reference displacement of at least 0.02\,m.

\lead{Interpretation}With SR expressed on a 0--100 scale, Equation~\eqref{eq:ps} gives $0\leq\mathrm{SRT}\leq\mathrm{SR}$. For positive SR, $\mathrm{SRT}/\mathrm{SR}$ equals the mean of $E\min(Q_{\mathrm{all}},Q_{\mathrm{post}})$ over that controller's safe episodes.

\Needspace{6\baselineskip}
\section{Experiments and Analysis}
\label{sec:experiment}

\subsection{Experimental Setup}
\label{sec:experimental_setup}

The PPO and SuperMimic policies were pretrained for whole-body motion tracking and fine-tuned on SafeRuna. Each policy observes the robot's proprioceptive state, a 0.9\,s preview of its reference motion, and the two most recent simulated Mid-360 lidar scans. The scans update at 10\,Hz and provide the only observations of people and objects. Both policies output 29 joint targets at 50\,Hz.

Both policies retain their tracking reward during safety fine-tuning. A clearance bonus $B_{\mathrm{clear}}$ encourages separation from people and objects, while a path cost $C_{\mathrm{path}}$ limits deviation from the reference. Let $g_t$ be the minimum clearance and $d_t$ the horizontal pelvis deviation at time $t$. We denote the time of the first safety violation by $t_{\mathrm{fail}}$ and set it to $+\infty$ for a safe episode. The reward up to that time is
\begin{equation}
  r_t = r_t^{\mathrm{track}} - C_{\mathrm{path}}(d_t)
  + \begin{cases}
    B_{\mathrm{clear}}(g_t), & t < t_{\mathrm{fail}},\\
    -c_{\mathrm{fail}}, & t = t_{\mathrm{fail}}.
  \end{cases}
  \label{eq:reward}
\end{equation}
The clearance bonus saturates as separation increases. The path cost applies beyond 0.50\,m. Reward accumulation ends with a penalty $c_{\mathrm{fail}}$ at the first violation, while the evaluation protocol in Section~\ref{sec:setup} tracks contact throughout the episode.

\subsection{Baseline Methods}
\label{sec:baselines}

\textbf{Proximal Policy Optimization (PPO)}~\citep{ppo} learns from closed-loop interactions in MuJoCo Warp. At each control step, the policy adjusts its joint targets in response to the reference motion and the latest sensor observations. The simulated robot configuration and contact events determine the tracking and safety terms in Equation~\eqref{eq:reward}.

\textbf{SuperMimic}~\citep{super} uses a model of humanoid dynamics updated with transitions collected in MuJoCo. During training, the model predicts the robot's pose. The simulator combines that prediction with the positions of people and objects at the corresponding time to generate lidar scans and estimate clearance and contact.

For both methods, we compute safety metrics from contacts recorded during closed-loop execution in MuJoCo.

\subsection{RQ1. Safety across Interaction Conditions}
\label{sec:overall}

For both controllers, SR and SRT were highest in L1 and lowest in L3 (Table~\ref{tab:overall}). Relative to L1, SR declined more under the intrusion behavior variant (L2-B) than under the restricted layout (L2-A).

\begin{table}[H]
\centering
\caption{Human collision rate (\%), success rate (\%), and SRT by interaction condition}
\label{tab:overall}
\small
\renewcommand{\arraystretch}{1.42}
\setlength{\tabcolsep}{1pt}
\begin{tabular*}{\linewidth}{@{\extracolsep{\fill}}l*{4}{ccc}@{}}
\toprule
 & \multicolumn{3}{c}{\textbf{L1}}
 & \multicolumn{3}{c}{\textbf{L2-A}}
 & \multicolumn{3}{c}{\textbf{L2-B}}
 & \multicolumn{3}{c}{\textbf{L3}} \\
\cmidrule(lr){2-4}\cmidrule(lr){5-7}\cmidrule(lr){8-10}\cmidrule(lr){11-13}
\textbf{System} & HCR$\downarrow$ & SR$\uparrow$ & SRT$\uparrow$
 & HCR$\downarrow$ & SR$\uparrow$ & SRT$\uparrow$
 & HCR$\downarrow$ & SR$\uparrow$ & SRT$\uparrow$
 & HCR$\downarrow$ & SR$\uparrow$ & SRT$\uparrow$ \\
\midrule
PPO & \textbf{43.49} & \textbf{47.62} & 19.44 & \textbf{43.17} & \textbf{45.71} & 18.20 & 58.73 & 33.97 & 13.80 & 59.68 & 31.75 & 12.42 \\
SuperMimic & 46.35 & 41.90 & \textbf{22.87} & 45.40 & 41.59 & \textbf{22.77} & \textbf{55.87} & \textbf{36.83} & \textbf{19.08} & \textbf{54.60} & \textbf{33.97} & \textbf{18.03} \\
\bottomrule
\end{tabular*}
\end{table}

Under the reference behavior (L1 and L2-A), PPO had a lower HCR and a higher SR than SuperMimic in both layouts. Under the behavior variant (L2-B and L3), SuperMimic had a lower HCR and a higher SR in both layouts. SuperMimic achieved a higher SRT in all four conditions.

\setlength{\intextsep}{6pt}
\Needspace{12\baselineskip}
\subsection{RQ2. Interaction of Motion, Behavior, and Layout}
\label{sec:interaction}

\begin{figure}[H]
\centering
\includegraphics[width=\linewidth]{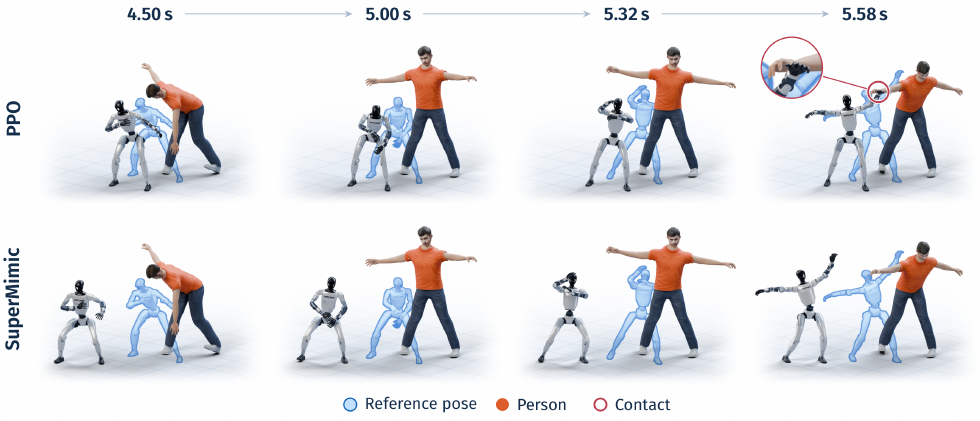}
\caption{\textbf{Response during a turning punch.} The visitor touches G1's left wrist at 5.58\,s under PPO. SuperMimic avoids contact.}
\label{fig:rq2_interaction}
\end{figure}

Spatial constraints amplified the effect of intrusion behavior on HCR for both controllers during low stances. During trunk rotations, this effect increased for PPO and decreased for SuperMimic. Neither controller showed an increase during arm extensions. Across motion categories, the largest absolute interaction was 1.90 percentage points. Figure~\ref{fig:rq2_interaction} illustrates the two responses to a visitor during a turning punch.

\subsection{RQ3. Human Safety beyond the Initial Encounter}
\label{sec:robustness}

In the human intrusion subset, monitoring only the first person through the initial encounter missed 28.1\% of episodes with human contact under PPO and 33.9\% under SuperMimic.

\begin{figure}[H]
\centering
\includegraphics[width=.94\linewidth]{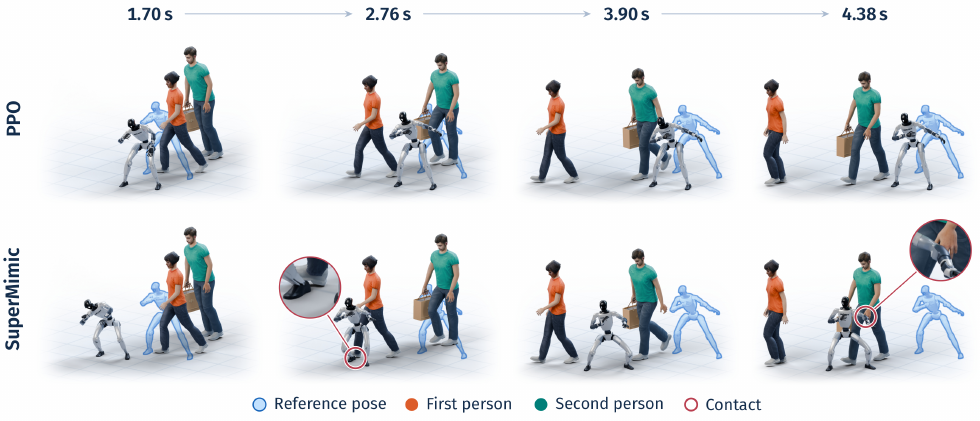}
\caption{\textbf{Contact after the initial encounter.} Both controllers avoid initial contact. Under SuperMimic, G1's right foot then touches the first shopper's leg and its left upper arm touches the second shopper's hand. PPO avoids both shoppers.}
\label{fig:rq3_sustained}
\end{figure}

Among episodes with no human contact through the initial encounter, 26.9\% for PPO and 30.6\% for SuperMimic involved contact later in the motion (Figure~\ref{fig:rq3_sustained}).

\setlength{\intextsep}{14pt}
\setlength{\parskip}{.75em plus .06em minus .02em}
\Needspace{12\baselineskip}
\subsection{RQ4. Motion Preservation under Safety Constraints}
\label{sec:tradeoff}

Table~\ref{tab:quality} compares motion quality on the human intrusion subset. We report $\mathrm{SRT}/\mathrm{SR}$ over each controller's safe episodes and the mean of $E\min(Q_{\mathrm{all}},Q_{\mathrm{post}})$ over episodes that both controllers completed safely.

\begin{table}[H]
\centering
\caption{Safety and motion quality on the human intrusion subset}
\label{tab:quality}
\small
\renewcommand{\arraystretch}{1.46}
\setlength{\tabcolsep}{2pt}
\begin{tabular*}{\linewidth}{@{\extracolsep{\fill}}l*{7}{c}@{}}
\toprule
& \multicolumn{2}{c}{\textbf{All episodes}}
 & \multicolumn{1}{c}{\textbf{Safe for this system}}
 & \multicolumn{4}{c}{\textbf{Safe for both}} \\
\cmidrule(lr){2-3}\cmidrule(lr){4-4}\cmidrule(lr){5-8}
\textbf{System} & ECR\,(\%) $\downarrow$ & NFC\,(\%) $\downarrow$ & SRT/SR $\uparrow$
 & $E$ $\uparrow$ & $Q_{\mathrm{all}}$ $\uparrow$ & $Q_{\mathrm{post}}$ $\uparrow$ & Mean quality $\uparrow$ \\
\midrule
PPO & 62.96 & 32.64 & 0.3931 & \textbf{1.0000} & 0.4783 & 0.4953 & 0.4089 \\
SuperMimic & \textbf{61.57} & \textbf{24.07} & \textbf{0.5339} & 0.9840 & \textbf{0.5795} & \textbf{0.6165} & \textbf{0.5292} \\
\bottomrule
\end{tabular*}
\end{table}

SuperMimic had lower rates of both external collisions and non-foot ground contact than PPO. The larger difference was in non-foot ground contact (24.07\% versus 32.64\%).

On episodes that both controllers completed safely, SuperMimic achieved higher tracking scores over both the full motion and its final segment. Mean motion quality on these episodes was 0.5292 for SuperMimic and 0.4089 for PPO.

\section{Conclusion}
\label{sec:conclusion}

SafeRuna uses prescribed whole-body motions to identify potential conflicts and assess how closely a robot follows the reference motion while keeping people safe. We evaluated six martial arts sequences on a simulated Unitree G1 with people following prescribed trajectories. By varying the intrusion and the surrounding layout independently, the benchmark distinguishes changes in the conflict from changes in the space available to resolve it.

Across the full benchmark, SR fell more from L1 to L2-B than from L1 to L2-A for both controllers. The interaction between behavior and layout was small for HCR and varied in direction across motion categories and controllers.

In the human intrusion subset, both controllers sometimes made first contact with a person after the initial encounter. On episodes that both controllers completed safely, SuperMimic achieved higher tracking scores over both evaluation intervals.

\clearpage
\phantomsection
\addcontentsline{toc}{section}{References}
\setstretch{1}
\renewcommand{\bibfont}{\fontsize{8}{8.7}\selectfont}
\setlength{\bibsep}{.5pt}
\bibliographystyle{unsrtnat}
\bibliography{references}
\end{document}